\documentclass{article}

\usepackage{microtype}
\usepackage{graphicx}
\usepackage{subcaption}
\usepackage{booktabs} % for professional tables
\usepackage{multirow}

\usepackage{hyperref}

\usepackage[preprint]{icml2027}

\usepackage{amsmath}
\usepackage{amssymb}
\usepackage{mathtools}
\usepackage{amsthm}

\usepackage[capitalize,noabbrev]{cleveref}

\theoremstyle{plain}

\theoremstyle{definition}

\theoremstyle{remark}

\usepackage[textsize=tiny]{todonotes}

\newcommand{\method}{\textsc{QScientist}}

\icmltitlerunning{Quantization Scientist: AI-Driven Discovery of Optimized Quantization Recipes for LLM Serving}

\begin{document}

\twocolumn[
  \icmltitle{\texorpdfstring{\makebox[0pt][r]{\raisebox{-0.3\height}{\includegraphics[height=1.8em]{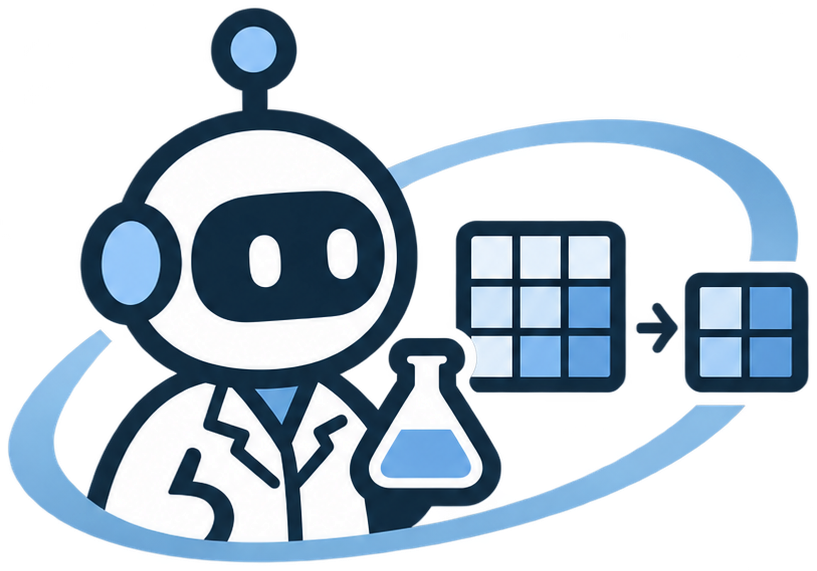}}\hspace{-0.5em}}\parbox[c]{0.74\textwidth}{\centering Quantization Scientist: Agent-Driven Discovery of Optimized Quantization Recipes for LLM Serving}}{Quantization Scientist: AI-Driven Discovery of Optimized Quantization Recipes for LLM Serving}}

  % the [accepted] option to the icml2027 package.


  \icmlsetsymbol{equal}{*}

  \begin{icmlauthorlist}
    \icmlauthor{Jeffrey T. H. Wong}{yyy,quetta}
    \icmlauthor{Cheng Zhang}{yyy}
    \icmlauthor{Wayne Luk}{yyy}
    \icmlauthor{Yiren Zhao}{yyy}
  \end{icmlauthorlist}

  \icmlaffiliation{yyy}{Imperial College London}
  \icmlaffiliation{quetta}{Quettaflop AI}
  % \icmlaffiliation{comp}{Quettaflop AI, Location, Country}

  \icmlcorrespondingauthor{Jeffrey T. H. Wong}{tsz.wong20@imperial.ac.uk}
  \icmlcorrespondingauthor{Cheng Zhang}{chengzhang98@outlook.com}
  \icmlcorrespondingauthor{Wayne Luk}{w.luk@imperial.ac.uk}
  \icmlcorrespondingauthor{Yiren Zhao}{a.zhao@imperial.ac.uk}

  \icmlkeywords{Quantization, LLM inference, Agents, Hardware-software co-design, ICML}

  \vskip 0.3in
]



\printAffiliationsAndNotice{}  % no special notice (required even if empty)

%%%%%%%%%%%%%%%%%%%%%%%%%%%%%%%%%%%%%%%%%%%%%%%%%%%%%%%%%%%%%%%%%%%%%%%%%%%%%%%
\begin{abstract}
Quantization reduces the memory, bandwidth, and compute requirements of LLM inference, but its end-to-end benefits are highly deployment-dependent. 
Typically, human experts propose a single quantization method and attempt to demonstrate its superiority across all model-hardware combinations, overlooking opportunities for deployment-specific optimization. 
To this end, we introduce \method{}, the first fully automated agentic framework that discovers novel quantization schemes specialized to the deployment at hand and co-designs quantization with its underlying GPU kernels to fully leverage native hardware primitives.
Without human intervention, \method{} surpasses the Pareto frontier of SoTA quantization methods on different downstream benchmarks, and consistently discovers genuinely novel quantization strategies across diverse GPU–model pairs.
For instance, in a 4-hour exploration, \method{} discovers quantization schemes that, at matching downstream accuracy, outperform SoTA MACaQ by 1.26$\times$ on the RTX PRO 6000 and NVIDIA's NVFP4 by 1.23$\times$ on the H200 served with vLLM.
\method{} enables practitioners to automatically obtain deployment-specific quantization schemes, 
without having to rely on generic solutions or costly manual co-design.
More broadly, our results highlight the potential of autonomous agents to optimize critical infrastructure components, such as LLM serving quantization, showcasing the full RSI (Recursive Self-Intelligence) potential of these agents.

\end{abstract}

%%%%%%%%%%%%%%%%%%%%%%%%%%%%%%%%%%%%%%%%%%%%%%%%%%%%%%%%%%%%%%%%%%%%%%%%%%%%%%%
\section{Introduction}
\label{sec:intro}

Quantization works by reducing the numerical precision of model weights and activations, it has become a key technique for improving the efficiency of Large Language Model (LLM) inference and a critical component of LLM serving infrastructure. 
While human experts have developed numerous quantization algorithms \citep{gptq,quarot,quipsharp}, two key properties make quantization an ideal proving ground for AI-driven scientific discovery \citep{aiscientist, aiscientist-v2}.
First, the quantization design space is vast, with optimal strategies often varying significantly across different model and hardware combinations \citep{qserve,marlin,haq}. Second, quantization enables verifiable rewards \citep{verifiable-rewards}
% \az{add cite on verifiable rewards}
in an agent-driven discovery loop, as improvements in efficiency or accuracy can be directly quantified through system and hardware level measurements.
To this end, we introduce \method{}, an agent-driven discovery flow that autonomously develops quantization strategies customized to specific model–hardware pairs. 
\method{} demonstrates the promise of AI scientists in optimizing LLM serving and paves the way for a broader exploration of recursive self-improvement (RSI) in systems design.

\method{} employs an agent that iteratively proposes and refines not only quantization schemes, but also their corresponding kernel implementations and memory layouts, guided by real evaluation feedback (\cref{sec:harness}). This enables effective utilization of hardware resources and the automatic discovery of strategies, such as mixed-precision configurations \citep{slim-llm,hawq-v2} 
and memory-efficient kernel variants \citep{marlin,deepgemm,humming,flashinfer}, which might be overlooked by human experts, especially when required to be applied in conjunction.
Although quantization offers clear, verifiable rewards, exhaustively evaluating every candidate design is computationally intractable. 
To overcome this, \method{} leverages efficient proxy metrics to rapidly estimate both model quality and speedup for each quantization recipe, enabling tractable exploration without the need for full deployment (\cref{sec:judge}). 
To help the agent to sustain long-horizon exploration, parallel workers operate together with fresh contexts and structured shared agent memory, preserving previous attempts, failed ideas, and scheme lineage across agent sessions (\Cref{sec:agent}). 
% We further compare four search strategies that decide which candidates to keep and which to build on, and find that maintaining a shared quality--speed Pareto frontier, from which workers can extend any point, yields the best frontier overall (\cref{sec:strategies}).
Among four search strategies, we find that allowing workers to build on any candidate along a shared quality--speed Pareto frontier yields the best overall trade-offs (\cref{sec:strategies}).
By combining these harness level designs, \method{} accelerates the discovery of quantization strategies that maximize real runtime gains within defined quality budgets. 

Our experiments show that \method{} can surpass SoTA quantization methods widely used in today's open-source serving engines, by inventing genuinely novel quantization recipes. 
For example, within 2 hours, \method{} discovers a new mixed-precision quantization scheme that outperforms standard NVFP4. The agent later begins to exploit hardware-specific primitives, such as the integer dot-product instructions (\texttt{dp4a}) for INT8 activations on H200 GPUs and native FP4 conversion instruction for a 3-bit KV cache on the RTX PRO 6000 GPUs.
% , resulting in up to 5.4\% additional decode speedup. 
These new strategies, discovered entirely through agentic search, demonstrate \method{}’s ability to surpass expert-designed solutions and reveal novel quantization solutions that produce significant end-to-end improvements for LLM inference.
We highlight the following contributions in the paper:

\begin{itemize}
    \item We present \method{}, to our knowledge, the first agent harness that automatically discovers deployment-specialized quantization schemes and co-designs them with the underlying GPU kernels. \method{} combines agent-guided exploration with fast evaluation proxies to efficiently navigate the joint quantization and kernel design space.

    % \item We demonstrate how \method{} specializes per-component quantization choices to hardware and workload characteristics, maximizing realized speedup under a given quality budget. We further show how quantization and kernel design inform each other. \az{Can we change this to we demosntrate how it combines strategies to come up with novel recipes and actually discuss them}

    \item We demonstrate how \method{} combines diverse
quantization strategies and kernel optimizations to discover
novel, deployment-specific quantization recipes. We analyze the discovered
design choices and discuss how hardware and workload
characteristics are related to their effectiveness.

    \item We evaluate \method{} end-to-end on two models across RTX PRO 6000, H200 and diverse datasets. Our results show that \method{} advances the Pareto frontier of model quality and realized speedup, achieving up to 3.15$\times$ speedup over BF16 at matched quality in 4 hours.
\end{itemize}

\section{Related Work}
\label{sec:related}

\begin{figure*}[t]
\centering
\includegraphics[width=\textwidth]{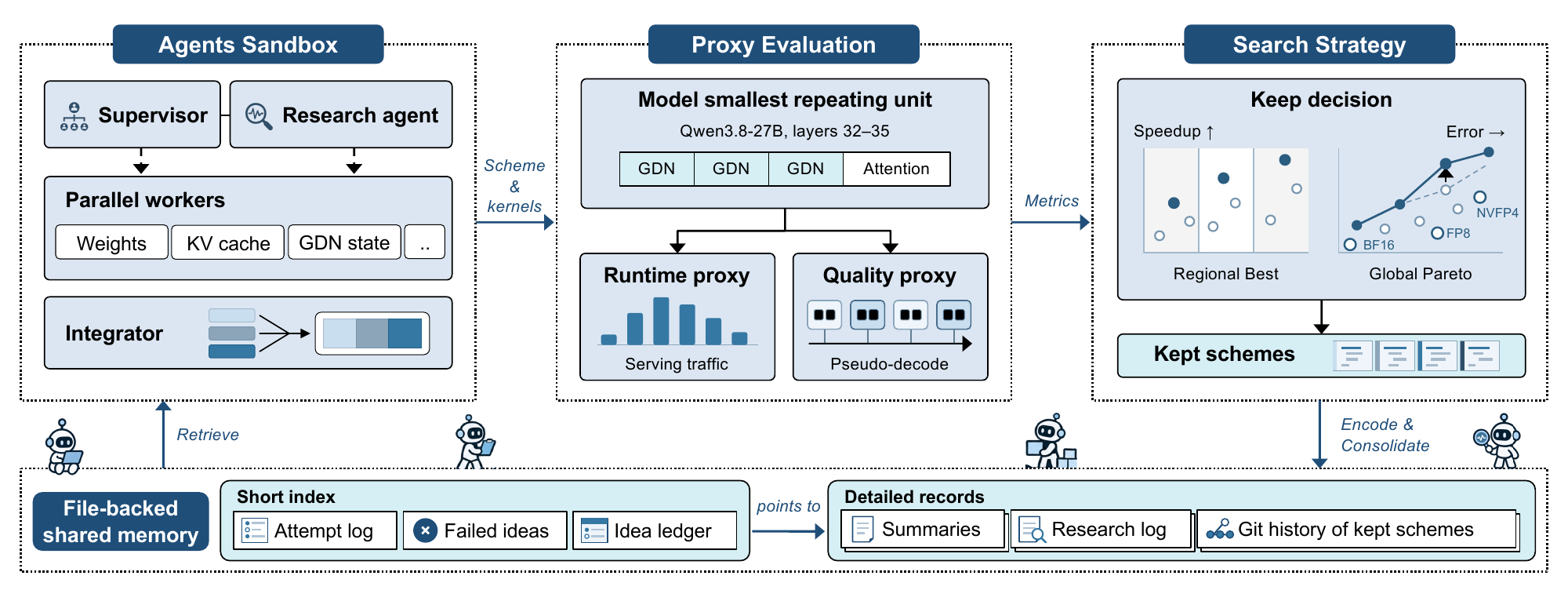}
\caption{
% \method{}. Agents in a sandbox (left) write a complete quantization scheme: parallel workers each
% take one part (weights, KV cache, recurrent state, \ldots), an integrator merges their changes, a supervisor steers the
% workers and a researcher feeds ideas. The judge (middle) scores the scheme on the model's smallest repeating unit with
% real weights: runtime on a grid weighted by serving traffic, and error by pseudo-decode replay of real agent traces.
% The search strategy (right) keeps a scheme if it improves the best of its error region or the Pareto front of error and
% speed, starting from references such as FP8 and NVFP4. Kept schemes, failed ideas, research notes and worker briefs live
% in shared files that seed the next attempts.
\textbf{Overview of \method{}.}
\textbf{Left:} Agents collaboratively develop quantization
schemes and specialized kernels in a sandbox, with parallel
workers optimizing individual components, an integrator
combining their changes, a supervisor guiding exploration,
and a research agent proposing new ideas.
\textbf{Middle:} The proxies evaluate each scheme on the
model's smallest repeating unit using workload-weighted
runtime measurements and quality proxy estimates from replaying
real agentic traces.
\textbf{Right:} The search strategy retains promising schemes
based on their accuracy--speed trade-offs, starting from
reference schemes such as FP8 and NVFP4.
Shared memory preserves discovered schemes, failed attempts,
and research insights to inform subsequent iterations.
}
\label{fig:arch}
\end{figure*}

\textbf{Post-training quantization.}
Weight-only quantization methods focus on mitigating quantization error. GPTQ \cite{gptq} leverages second-order information to compensate for rounding errors, AWQ \cite{awq} protects activation-salient weight channels, and QuIP\# and AQLM \cite{quipsharp,aqlm} jointly quantize groups of weights using vector codebooks. A complementary line of work, including LQER, QERA, Caldera and $A^3$ \cite{lqer,qera,slim, caldera,a3}, compensates for quantization error by augmenting quantized weights with low-rank or higher-precision components. 

Quantizing activations introduces the additional challenge of handling outliers. LLM.int8() \cite{llmint8} isolates outliers through mixed-precision decomposition, while SmoothQuant \cite{smoothquant} shifts quantization difficulty from activations to weights, and QuaRot and SpinQuant \cite{quarot,spinquant} suppress outliers by rotating hidden representations. More recently, MACaQ \cite{macaq} combines per-channel scaling, block-Hadamard transforms, and Hessian-aware code refinement to improve MXFP4 weight-activation quantization.
Disaggregated quantization and Mix-qaunt \cite{disaggquant, mix-qaunt} recognizes the distinct computational characteristics of prefill and decode, applying different quantization formats to each stage.
Rather than developing methods to reduce quantization error
under predefined configurations, \method{} builds on these
techniques to automatically discover quantization schemes
that maximize realized speedup for a given deployment.

\textbf{KV-cache quantization.}
KV-cache quantization reduces the memory footprint and bandwidth
requirements of decoding, particularly for long
contexts. KIVI \cite{kivi} quantizes keys per channel and values per token; KVQuant
\cite{kvquant} adds pre-RoPE and non-uniform key quantization for long contexts; TurboQuant \cite{turboquant} rotates
vectors before scalar quantization, with near-optimal distortion; KVarN \cite{kvarn} shows that cache errors accumulate
over long decoding and normalizes the cache's variance along both axes. Following KVarN, our proxy measures error by
pseudo-decoding long traces on the scheme's own cache (\cref{sec:judge}). Another line of work reduces KV-cache costs through selective retrieval and eviction. TesseraKV \cite{TesseraKV} and AgentKV \cite{agentkv} leverage activation statistics to guide these decisions. Such approaches are complementary to quantization.

\textbf{Formats, mixed precision, and kernel co-design.}
The runtime benefits of quantization depend on both the numerical
format and its kernel implementation. Block-scaled formats \citep{block-based-quantization} such as
MX \cite{mx} and NVFP4 \cite{nvfp4} enable native 4-bit tensor-core
arithmetic on recent GPUs. In memory-bound regimes, however,
realizing the benefits of reduced memory traffic requires efficient
dequantization, as demonstrated by Marlin's mixed-precision INT4
GEMMs \cite{marlin}.
Prior work has explored hardware-aware quantization and kernel
co-design. HAQ \cite{haq} searches for per-layer bit widths using
hardware performance feedback, while QServe \cite{qserve} co-designs
W4A8 quantization and a 4-bit KV cache with specialized kernels.
While these approaches target specific workload regimes or search
over predefined quantization configurations and kernels,
\method{} jointly explores numerical precisions, formats, and
kernel implementations, guided by performance measurements on
the target hardware and workload.

\textbf{Agents for inference optimization.} LLM-driven program search has found new constructions in mathematics
\cite{funsearch} and faster algorithms and kernels \cite{alphaevolve}, and agents run machine-learning experiments
\cite{aide}, write research papers \cite{aiscientist} and rewrite their own code \cite{dgm}. For GPU code, KernelBench and SOL-ExecBench
\cite{kernelbench, solbench} measures whether models write correct and fast kernels, and the AI CUDA Engineer
\cite{aicudaengineer} translates and optimizes PyTorch operators. SpecPilot \cite{specpilot} runs parallel agents
against a cost model to discover lossless speculative-decoding algorithms together with their systems optimizations.
Closest to our work, QDA \cite{qda} lets an agent design a post-training quantization recipe for a given model and
precision from a library of public methods; it scores candidates by their KL divergence from the original model and
produces checkpoints that run on existing serving kernels. 

Unlike these existing approaches, \method{}'s agents design the whole quantization scheme end-to-end, choosing each component's precision and format and writing the kernels that read them, and
maximize the realized speedup on the target GPU and workload under a quality budget.

%%%%%%%%%%%%%%%%%%%%%%%%%%%%%%%%%%%%%%%%%%%%%%%%%%%%%%%%%%%%%%%%%%%%%%%%%%%%%%%
\section{\method{}}
\label{sec:harness}
% Followed this style
% We first formalize this co-retrieval principle by modeling queries as a distribution in Section 3.1, then
% derive the partition solution in Section 3.2 and a corresponding gating strategy in Section 3.3. Since
% the distribution of queries at decode time is unavailable when pages are constructed, we discuss how
% to estimate its covariance from the context and downstream instruction in Section 3.4.

% \begin{itemize}
%     \item We first formulate the problem and the design space it spans: given a model, target hardware, and workload, find the quantization scheme, [across per-component precision and format, quantization method, and kernel design], that [maximizes realized speedup subject to a quality budget].
    
%     \item We then introduce cheap proxies that make evaluating each candidate tractable, estimating both realized speedup and quality without full deployment.
%     \item We briefly outline the agentic loop that proposes, implements, and evaluates candidate schemes for rapid iteration.
%     \item We describe four search strategies that determine which candidates count as progress toward the objective.
% \end{itemize}

We first formulate deployment-specialized quantization as a joint search over per-LLM-component precisions, formats, quantization methods, and kernel designs to maximize realized speedup under a quality budget (\cref{sec:problem}). We then introduce proxies for estimating model quality and realized speedup without full deployment (\cref{sec:judge}), followed by the agentic loop that iteratively proposes, implements, and evaluates candidate schemes (\cref{sec:agent}). Finally, we describe four search strategies that guide exploration toward the optimization objective (\cref{sec:strategies}).

% \subsection{Problem Formulation and Design Space}
% \begin{itemize}
%     \item problem formulation, how quality is define, how realized speedup is defined. Equation

%     \begin{equation}
%     \label{eq:objective}
%     \begin{aligned}
%       \max_\pi \;& S_{H,W}(\pi) \\
%       \text{s.t.}\;\; & D_M(\pi) \le \varepsilon,\;\; \mathrm{TTFT}_{H,W}(\pi) \le \tau,\;\; \mathrm{Mem}_{H}(\pi) \le \mathrm{Mem}(H).
%     \end{aligned}
%     \end{equation}

%     \item exposed search space in given a model, target hardware, and workload. 
%     \begin{itemize}
%         \item what to quantised: weights per component (attention, MLP, embeddings, LM head), activations, KV cache.
%         \item How to quantize: precision, format, granularity, and method.
%         \item When: different schemes for prefill and decode.
%         \item How to execute: kernel and system design (fused dequantization, layout, use of native low-precision units).
%     \end{itemize}
% \end{itemize}

\subsection{Problem Formulation and Design Space}
\label{sec:problem}

Given a model $M$, target hardware $H$, and workload $W$,
we seek a quantization scheme $\pi$ that maximizes realized
speedup while satisfying a quality budget and deployment
constraints. Let $S_{H,W}(\pi)$ denote the end-to-end speedup over unquantized inference and $D_M(\pi)$ denote the corresponding degradation in model quality. We formulate the objective as
\begin{equation}
\label{eq:objective}
\begin{aligned}
    \max_\pi \quad & S_{H,W}(\pi) \\
    \text{s.t.}\quad
    & D_M(\pi) \le \varepsilon, \\
    & \mathrm{TTFT}_{H,W}(\pi) \le \tau, \\
    & \mathrm{Mem}_{H,W}(\pi) \le \mathrm{Mem}(H),
\end{aligned}
\end{equation}
where $\varepsilon$ specifies the maximum allowable quality
degradation, $\tau$ bounds the time to first token, and
$\mathrm{Mem}(H)$ denotes the available device memory.

To fully exploit the opportunities for deployment specialization,
we expose a design space spanning both quantization algorithms
and their system implementations. This space encompasses four
dimensions:

\begin{itemize}
    \item \textbf{What to quantize.} Quantization can be applied
    selectively to the weights of different LLM model components
    (attention, MLP, embeddings, and LM head), activations,
    and the KV cache.

    \item \textbf{How to quantize.} Each component can adopt
    a different numerical precision, format, quantization
    granularity, and quantization method.

    \item \textbf{When to quantize.} Quantization configurations
    can differ between prefill and decode to account for
    their distinct performance bottlenecks.

    \item \textbf{How to execute.} Each quantization configuration
    can be paired with specialized kernel and system implementations,
    including fused dequantization, optimized memory layouts,
    and the use of native low-precision compute primitives.
\end{itemize}

% These design choices are tightly coupled: a quantization
% configuration that offers substantial theoretical savings may
% yield little realized speedup without an efficient GPU kernel,
% while the effectiveness of that GPU kernel depends on the target
% hardware and workload. Instead of optimizing these choices
% in isolation, \method{} explores them jointly to discover
% the best quality--speedup trade-off for a given deployment.% \az{Can we estimate roughtly how large is the design space?}

These design choices are tightly coupled: a quantization
configuration that offers substantial theoretical savings may
yield little realized speedup without an efficient GPU kernel,
while the effectiveness of that GPU kernel depends on the target
hardware and workload. Jointly optimizing these choices, however, leads to an enormous design space. Qwen3.8-27B alone contains 256 linear projections. Even a coarse estimate, considering six bit widths, three numerical formats, five scaling granularities, and three rounding methods per projection, yields $270^{256} \approx 10^{622}$ possible weight quantization configurations. The space expands further with activation and KV-cache quantization, stage-specific configurations, and open-ended kernel implementations.
Instead of optimizing these choices
in isolation, \method{} leverages proxies and agentic search to jointly explore this space and discover effective quality--speed trade-offs for a given deployment.

% \subsection{Runtime and Quality Proxy}
% \label{sec:judge}
% \begin{itemize}
%     \item Quality proxy
%     \item Runtime proxy
% \end{itemize}

\subsection{Runtime and Quality Proxy}
\label{sec:judge}

To enable rapid exploration of the design space, \method{} uses fast proxies to estimate model quality and realized speedup without fully deploying each candidate. 
Instead of operating on the entire model, we evaluate quantization schemes and their kernels on the smallest repeating unit. 
For example, this unit comprises three Gated-DeltaNet layers and one full-attention layer in Qwen3.8-27B. 
For a conventional GPTQ scheme, unit-level calibration and evaluation take three minutes, compared with roughly 40 minutes for the whole model. This reduces evaluation time by more than an order of magnitude, even before accounting for serving engine integration (Appendix~\ref{app:harness},
\cref{tab:proxycost}).
% \jf{on it, getting measurement currently}
% \az{Do we have something to say how much XXX time reduction these proxies provides compared to full model?}

\textbf{Quality proxy.}
We estimate quality degradation by measuring the output error of
the quantized unit relative to its BF16 counterpart on representative
sessions $\mathcal{S}_W$ drawn from the target workload.
Given an input $x$, let $y$ and $y_{\text{ref}}$ denote the outputs
of the quantized and BF16 units, respectively. We measure the
relative error of the unit's residual update as
$\lVert y - y_{\text{ref}}\rVert /
\lVert y_{\text{ref}} - x\rVert$.
Following KVarN \cite{kvarn}, we replay sessions using each candidate's
own quantized cache to capture the accumulation of quantization errors over long contexts. We aggregate errors separately across prefill and decode and take the larger of the two as our quality
proxy $E$.

\textbf{Runtime proxy.}
We estimate realized speedup by benchmarking the quantized unit
against its BF16 counterpart under representative workload
conditions. For decode, we measure the per-token latency at
$K$ cached-context lengths $C_1, \dots, C_K$ derived from the workload traffic distribution and compute a
workload-weighted speedup:
\begin{equation}
\label{eq:speedup}
    R_{H,W}(\pi) =
    \sum_{k=1}^{K} w_k
    \frac{T_{\text{BF16}}(C_k)}{T_\pi(C_k)},
\end{equation}
where $T_\pi(C_k)$ denotes the per-token latency and $w_k$
reflects the proportion of output tokens associated with each
context length. Similarly, we estimate prefill performance
across representative combinations of new-token counts and cached prefix lengths
% \cz{`prompt and cached-context' is a bit unclear. maybe use `new-token counts and cached prefix lengths` here}
, ensuring that decode speedups do not come at the expense of TTFT degradation. Future details are provided in Appendix~\ref{app:harness}.
Together, these two proxies enable \textbf{fast, automated, and faithful} evaluation (\Cref{sec:deploy}) of both quantization quality and realized speedup.

\subsection{Agents and Memory}
\label{sec:agent}

\begin{figure*}[t]
\centering
\includegraphics[width=\textwidth]{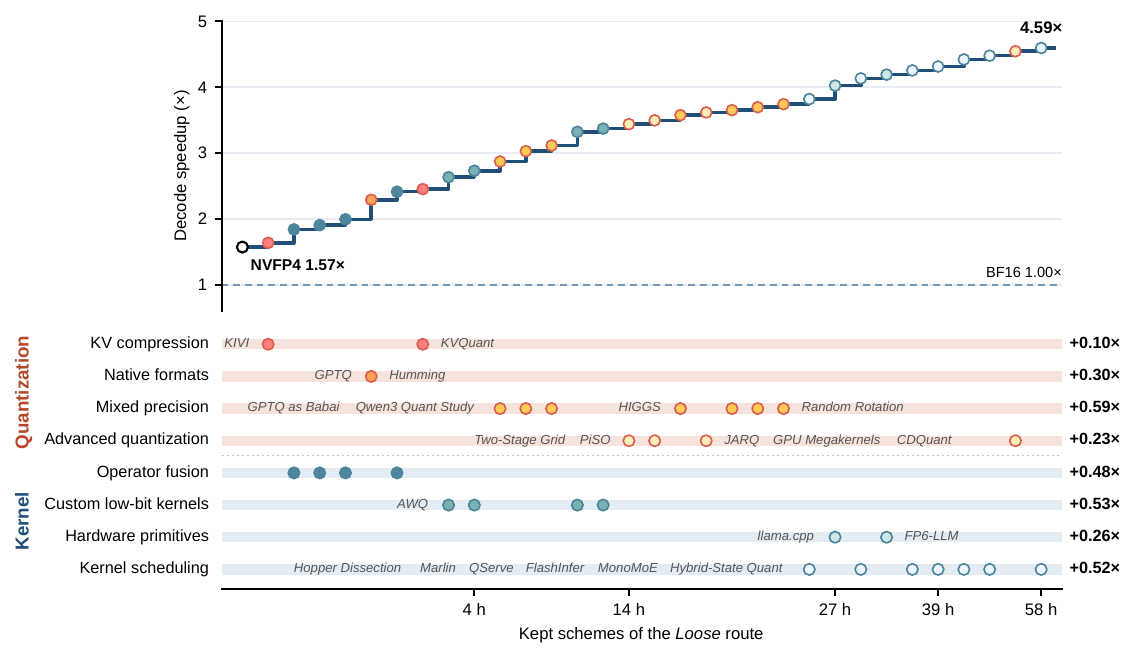}
\caption{
% Evolution of the 60\,h \method{} search for Qwen3.8-27B on the H200
% (\textit{Loose} budget). \textbf{Top:} decode speedup of the retained
% scheme throughout the search, as measured by the runtime proxy on one
% repeating unit against a BF16 baseline fused as vLLM serves it
% (\cref{sec:judge}); end-to-end speedups in vLLM are in
% \cref{tab:mainh200}. \textbf{Bottom:} optimization moves
% and their cumulative speedup contributions.
% Quantization moves (warm colors) and kernel moves (cool colors)
% alternate, with changes in format or precision creating opportunities
% for kernel optimization. Gray labels
% name the sources and papers behind each scheme.
% Per-step details are provided in
% \cref{fig:regiondecisions}.
Evolution of the 60\,h \method{} search for Qwen3.8-27B on the H200
(\textit{Loose} budget). \textbf{Top:} decode speedup of the retained
scheme, measured using the unit-level runtime proxy against a BF16
baseline with vLLM-equivalent fusion (\cref{sec:judge}).
End-to-end speedups in vLLM are reported in \cref{tab:mainh200}.
\textbf{Bottom:} optimization moves and their cumulative speedup
contributions. Quantization moves (warm colors) and kernel moves
(cool colors) alternate, as changes in format or precision create
new opportunities for kernel optimization. Gray labels indicate
the research sources and papers informing each scheme.
Per-step details are provided in \cref{fig:regiondecisions}.
}
\label{fig:roadmap}
\end{figure*}
\textbf{Agentic loop.}
As illustrated in \cref{fig:arch}, each worker starts from a
previously accepted scheme and uses shared memory to inform
its next design. The worker proposes and implements changes
to the quantization scheme and its corresponding kernels,
guided by profiling and roofline analysis tool. The candidate is
then evaluated using the proxies described in \cref{sec:judge},
and the results determine whether it is retained according to
the search strategy (\cref{sec:strategies}). Each attempt
starts with a fresh agent context, with progress carried
forward through shared memory.

\textbf{Parallel exploration.}
To enable efficient exploration, multiple workers explore the design space concurrently on separate GPUs, focusing on different model components.
Shared memory coordinates exploration and avoids redundant
attempts, while an integrator combines independently
successful designs. A research agent further supports
exploration by identifying promising techniques from the
literature. The supervisor agent
periodically reviews progress, redirects stalled workers by
editing their briefs, and audits kept schemes
(Appendix~\ref{app:harness}).

\textbf{Shared memory.}
To support iterative and traceable exploration, shared memory
separates encoding, consolidation, and retrieval. Workers
encode what they tried and measured, while the research agent
records findings with supporting sources. The harness
consolidates these records into structured logs of previous
attempts, failed ideas, and research findings, checked against
the sources the research agent read, maintaining a compact
index that summarizes each entry and points to its detailed
record. During retrieval, workers scan the index to identify
relevant information and access detailed records on demand,
avoiding the need to load the entire search history. Each
accepted scheme also records its parent, enabling workers to
build on previous discoveries and allowing us to trace the
design decisions behind the final schemes
(\cref{fig:roadmap}).

% To make exploration iterative and traceable, the harness
% maintains a shared record of attempted schemes, their proxy
% scores, failed ideas and their causes, and findings from the
% research agent. Each accepted scheme also records its parent,
% allowing subsequent workers to build on previous discoveries
% and enabling us to trace the design decisions that lead to
% the final scheme (\cref{fig:regiondecisions}).

\textbf{Evaluation integrity.}
To prevent agents from exploiting the proxies rather than
improving the quantization scheme, the harness protects
evaluation code and traces through access restrictions or
auditing. Unseen evaluation traces discourage output caching
and computation skipping, while consistency checks ensure
that the execution paths used for runtime and quality
evaluation are numerically consistent. Memory consumption
is measured independently, and quality is further evaluated
on a held-out model unit to assess generalization (Appendix~\ref{app:harness}).

% \subsection{Search Strategies}
% \label{sec:strategies}
% The agentic loop leaves open two decisions that shape the agent's optimization behavior: \emph{retention}, i.e., which evaluated candidates to keep, and \emph{expansion}, i.e., which kept candidate the agent should start its next proposal from. We consider four strategies that make these decisions differently.
% \begin{itemize}
% \item \textbf{[Name 1].} [Retention: e.g., keeps only the best feasible candidate.] [Expansion: e.g., always proposes from the current best.] This yields [behavior, e.g., greedy hill-climbing], which [when it helps, e.g., converges quickly under tight quality budgets but can stall in local optima].
% \end{itemize}
\subsection{Search Strategies}
\label{sec:strategies}

The agentic loop leaves open two decisions that shape the search:
\emph{retention}, which evaluated candidates to keep, and
\emph{expansion}, which retained candidate to build upon in the
next attempt. We consider four strategies that differ in how
they make these decisions. All strategies enforce the deployment
constraints in \cref{eq:objective} and explore three quality
budgets defined by the baseline quantization schemes
(\cref{sec:setup}). Details are provided in Appendix~\ref{app:harness}.

\begin{itemize}
    \item \textbf{Single Best.}
    We retain the best scheme within each quality budget, but
    all workers build upon the best scheme in the loosest region.
    This strategy concentrates exploration on a single quality
    budget, enabling rapid progress but potentially leaving
    tighter budgets underexplored.

    \item \textbf{Regional Best.}
    The best scheme within each quality budget and
    distribute workers across regions is retained, each building upon its
    regional best. This strategy explores all quality budgets
    concurrently, but limits the transfer of discoveries across
    regions.

    \item \textbf{Regional Pareto.}
    Instead of retaining a single best scheme per region, we maintain a shared Pareto frontier of quality and realized speedup. Workers build upon the fastest scheme within their assigned quality budget. This allows regions to benefit from shared discoveries while keeping exploration within their respective budgets.

    \item \textbf{Global Pareto.}
    We maintain the same shared Pareto frontier but allow workers
    to build upon any point on it. By removing regional
    restrictions on expansion, this strategy enables workers to
    explore along the frontier and build upon discoveries made
    under different quality budgets.
\end{itemize}

We compare these four strategies under the same computational
budget and worker configuration in \cref{sec:eval}.

\section{Discovered Quantization Design Points}
\label{sec:discovered}

We examine the quantization schemes discovered by \method{} for
Qwen3.8-27B on the RTX PRO 6000 and H200, highlighting how design
choices adapt to native precision support, memory bandwidth,
and workload characteristics. \Cref{fig:roadmap} illustrates the evolution of these designs. 

\textbf{Native precision support.} At batch-1 decode, matrix multiplications reduce to matrix-vector operations, limiting the benefits of FP8 and FP4 tensor cores.
\method{} hence drops activation quantization in these
formats on both GPUs, consistent with \cite{disaggquant}.
On the RTX PRO 6000, without activation quantization, INT8 W8A16 matches the speedup of Qwen's FP8 W8A8 checkpoint (1.75$\times$) while reducing error from 0.062 to 0.020. On the H200, \method{} similarly replaces FP8 W8A8 with weight-only INT4 kernels.
Hardware-specific instructions further shape the choice of
numerical formats. On Blackwell, \method{} exploits native FP4
conversion instructions to reduce KV-cache dequantization latency
from 263 to 197\,$\mu$s at a context length of 230k tokens.
It further restricts the representable values of a 3-bit cache
to a subset of FP4, reducing memory traffic while retaining
efficient dequantization. On the H200, which lacks this
instruction, \method{} instead adopts integer KV-cache formats.

\textbf{Memory bandwidth.}
The higher memory bandwidth of the H200 (4.8\,TB/s versus
1.8\,TB/s on the RTX PRO 6000) shifts the trade-off between
memory savings and dequantization overhead. While 3-bit GEMV
runs near the streaming bandwidth limit on the RTX PRO 6000,
it becomes ALU-bound on the H200. To alleviate this bottleneck,
\method{} quantizes decode activations to INT8, not to exploit
tensor cores, but to enable \texttt{dp4a} instructions in GEMV,
accelerating decode by 5.4\% at negligible quality cost.

The same ALU limit also decides a format choice. A non-uniform 3-bit grid reduces quantization error at the same memory footprint, but its levels must be computed or looked up during dequantization. On the RTX PRO 6000, computing them arithmetically made the GEMV ALU-bound and slower; with a look-up that replaces an arithmetic step of the uniform decode, the format accelerates decode by 1.95\%. On the H200, the look-up adds instructions to the already ALU-bound GEMV and slows decode by 5.5\%. \method{} therefore keeps the format on the RTX PRO 6000 but rejects it on the H200.

\textbf{Workload characteristics.}
The discovered schemes also reflect the relative importance
of prefill and decode in the target workload. With high cache
reuse, \method{} prioritizes decode speed while treating TTFT
as a constraint. It maintains separate weight representations
for the two stages, using BF16 during prefill to preserve the
accuracy of the KV cache and recurrent states, and 3-bit weights
during decode. Retaining BF16 prefill reduces decode error from
0.249 to 0.243 and improves relative TTFT performance from
0.90 to 0.97, allowing \method{} to spend the recovered quality
budget on quantizing more projections to 3 bits during decode.
This contrasts with disaggregated quantization \cite{disaggquant},
which quantizes prefill more aggressively: with high cache reuse,
prefill is the less costly stage to retain at full precision.

Context length further shapes per-component precision choices.
Under uniform 6-bit quantization, error grows from 0.050 to
0.065 as context length increases. Selectively raising the
precision of attention query, key, and value projections to INT8
stabilizes the error at approximately 0.052, with only a 1.5\%
increase in memory traffic.

\textbf{Quantization and kernel co-design.}
These examples illustrate the bidirectional relationship
between quantization and kernel design. Efficient kernels
are essential to realizing the potential of lower precision:
on the H200, NVIDIA's NVFP4 checkpoint achieves only 48\%
of its byte-roofline ceiling, while \method{}'s specialized
INT4 GEMV outperforms the stock kernel by 7.4\% on the same
quantized weights. Conversely, as the preceding examples
show, hardware primitives and kernel bottlenecks directly
shape the choice of numerical formats and precision.
This interplay motivates jointly optimizing quantization
and kernels for the target hardware and workload.

\section{Evaluation}
\label{sec:eval}
\begin{figure*}[t]
\centering
\includegraphics[width=\textwidth]{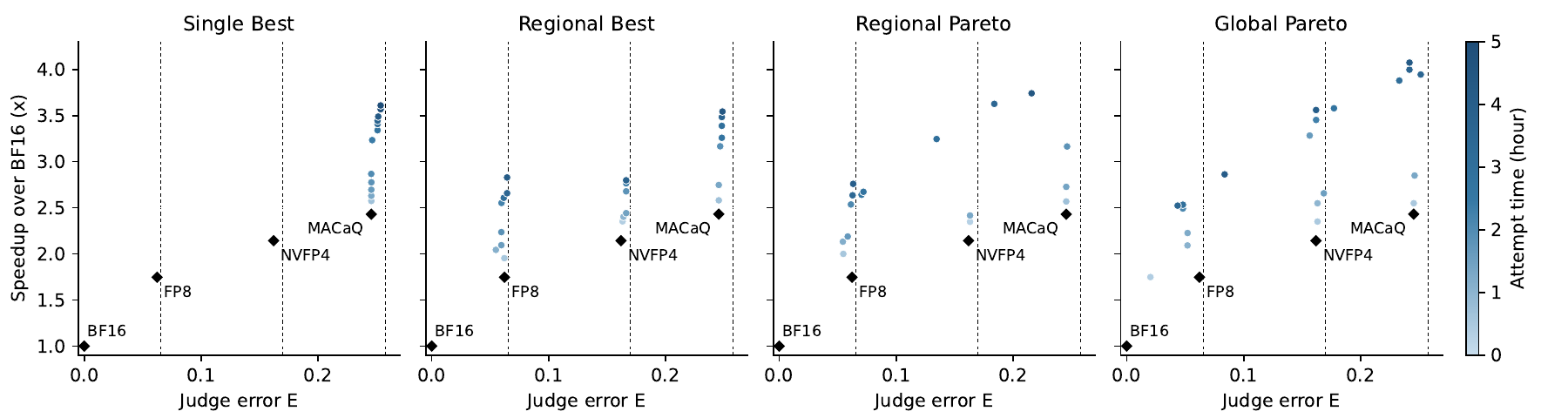}
\caption{
% Search progress of the four strategies on Qwen3.8-27B (RTX PRO 6000): every scheme each strategy kept, at its
% judged error and decode speedup, coloured by when it was kept (4\,h of search, then the integrator merges queued
% changes). Diamonds: references; dashed lines: the three error bounds.
Search progress across strategies.
Retained schemes from the four search strategies on
Qwen3.8-27B (RTX PRO 6000), plotted by their proxy error
and decode speedup. Each point is colored by its retention
time during the 4\,h search and subsequent integration
of queued changes. Diamonds denote reference schemes,
and dashed lines indicate the three quality budgets.
}
\label{fig:strategykept}
\end{figure*}

We describe the experimental setup (\cref{sec:setup})
and validate the fidelity of our unit-level proxies against
whole-model measurements in vLLM (\cref{sec:deploy}).
We then compare the effectiveness of different search
strategies and evaluate the quality--runtime trade-offs
achieved across models and hardware platforms
(\cref{sec:results}). Finally, we investigate the benefits
of a larger search budget and quantify the cost of
optimization (\cref{sec:h200}).

\subsection{Setup}
\label{sec:setup}
% \begin{itemize}
%     \item Explain the model, hardware, benchmarks, the underlying agent model, serving engine detail.
%     \item Source of the distribution data, traffic data used to construct the proxy.
%     \item Explain the baseline.
% \end{itemize}

\textbf{Models and hardware.}
We evaluate \method{} on Qwen3.8-27B and Qwen3.5-9B,
two hybrid models that interleave Gated-DeltaNet (GDN) \cite{gdn}
and full-attention layers. We target two GPUs with distinct
memory bandwidths and native precision support: the
4x RTX PRO 6000 (Blackwell; 1.8\,TB/s, FP8 and FP4 tensor cores)
and 4x the H200 (Hopper; 4.8\,TB/s, FP8 tensor cores).

\textbf{Agent setup.}
Each run comprises three workers, an integrator, and a
research agent, with the workers and research agent running
Claude Code with Opus 5.5. Unless otherwise stated, we use
the Global Pareto strategy and run the search for 4\,h on
the RTX PRO 6000 and 60\,h on the H200.
Both proxies use agentic coding traces from Open-SWE-Traces
\cite{openswetraces}. The quality proxy uses 12 sessions of
25k--250k tokens, with another 12 held out for validation,
while the runtime proxy uses traffic from the same agent
harnesses to capture the workload distribution.

\textbf{Baselines.}
We compare against BF16 and publicly available quantized
checkpoints, including Qwen's FP8 \cite{qwenfp8ckpt}, NVIDIA's \cite{nvidianvfp4ckpt} and Unsloth's
\cite{unslothnvfp4ckpt} NVFP4, and MACaQ \cite{macaq} on the RTX PRO 6000.
For Qwen3.5-9B, which lacks official quantized checkpoints,
we use AxionML's public NVFP4 checkpoint \cite{axionnvfp4ckpt} and reproduce
other baselines using their original quantization recipes.
The baseline checkpoints adopt different quantization recipes. 
NVIDIA's NVFP4, produced using Model Optimizer \cite{modelopt}, 
adopts mixed precision, quantizing the MLPs and LM head to NVFP4 while retaining attention and Gated-DeltaNet projections in FP8. 
Unsloth's NVFP4 additionally retains the LM head and the MLPs of the last eight layers in FP8 and uses an FP8 KV cache. 
In contrast, AxionML's checkpoint, also produced using Model Optimizer, uniformly quantizes all linear projections to NVFP4. Qwen's FP8 uses $128\times128$ block-wise weight quantization with dynamic FP8 activations.
Detailed recipes are provided in \cref{tab:baselinerecipes}.

\textbf{Quality budgets.}
The search explores three quality budgets, \textit{Tight},
\textit{Mid} and \textit{Loose}, set 5\% above the error of
FP8, NVFP4 and MACaQ, respectively: $E \le 0.065$, $0.170$
and $0.257$ for Qwen3.8-27B.

\textbf{End-to-end evaluation.}
We evaluate model quality on GSM8K, HumanEval, LiveCodeBench
v6, and GPQA-Diamond, and measure realized speedup relative
to BF16 using end-to-end task latency at batch size 1.
All methods run in vLLM \cite{vllm}, with \method{}'s
discovered kernels integrated after the search
(\cref{sec:deploy}). Additional experimental details
are provided in Appendix~\ref{app:setup}.

% \subsection{Deployment}
% \input{figures/05_fidelity}
% \label{sec:deploy}
% \begin{itemize}
%     \item We only port the optimised kernel to serving engine at the end and this is similar to what QDA does to avoid relaunching the serving engine frequently.
%     \item Experiment on validating the proxy, we extrapolate the runtime by multipling the unit speedup with lm head. For quality we compare the unit output error with the whole model kv and ppl on wikitext.
% \end{itemize}

\subsection{Deployment and Proxy Fidelity}
\label{sec:deploy}

\textbf{Deployment.}
The search operates entirely on the proxies, avoiding repeated deployment in the serving engine. Only the final schemes are integrated into vLLM \cite{vllm} through runtime patches to its weight-loading mechanism, KV-cache backend, and recurrent decode step. This allows vLLM to execute each scheme's specialized kernels and cache format with minimal code changes.

\begin{figure}[h]
\centering
\includegraphics[width=\columnwidth]{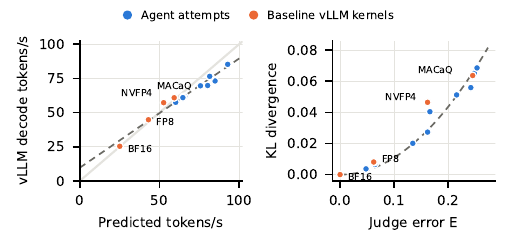}
\caption{Unit-level proxies accurately predict whole-model performance
in vLLM.
\textbf{Left:} Measured versus predicted batch-1 decode speed
at a context length of 50k tokens.
\textbf{Right:} Whole-model KL divergence from BF16 versus
proxy error $E$.}
\label{fig:fidelity}
\end{figure}

\begin{table*}[t]
\caption{
% Qwen3.8-27B and Qwen3.5-9B on one RTX PRO 6000\prelim: accuracy (\%) and speedup over BF16 in batch-1 task latency. Each of our schemes
% (\textit{Tight}, \textit{Mid}, \textit{Loose}) is listed with the reference whose error bound it was searched within; all run in vLLM with their own kernels.
% For Qwen3.5-9B no official quantised checkpoints exist: NVFP4 is AxionML's public checkpoint (every linear in NVFP4), and the swarm's
% regions were set by references made with their makers' recipes (Appendix~\ref{app:eval}); its accuracies are means over 3 samples per problem.
% Protocol, samples per problem, standard errors and the latency model are in Appendix~\ref{app:eval}.
End-to-end accuracy and speedup on RTX PRO 6000 of a 4 hours search.
We report benchmark accuracy (\%) and speedup over BF16
in batch-1 task latency for Qwen3.8-27B and Qwen3.5-9B.
Each discovered scheme (\textit{Tight}, \textit{Mid},
\textit{Loose}) is paired with the reference defining
its search quality budget. All schemes run in vLLM with
their respective kernels. For Qwen3.5-9B, which lacks
official quantized checkpoints, we use AxionML's public
NVFP4 checkpoint. Accuracy for this model is averaged over three samples per problem.
Bold marks the best value within each quality budget.
% Further evaluation details, including sampling protocols, standard errors, and latency measurements, are provided in Appendix~\ref{app:eval}.
}
\label{tab:main}
\centering\small\setlength{\tabcolsep}{2.6pt}
\begin{tabular}{l cc cc cc cc cc}
\toprule
 & \multicolumn{2}{c}{GSM8K} & \multicolumn{2}{c}{HumanEval}
 & \multicolumn{2}{c}{LiveCodeBench v6} & \multicolumn{2}{c}{GPQA-Diamond} & \multicolumn{2}{c}{Mean} \\
\cmidrule(lr){2-3}\cmidrule(lr){4-5}\cmidrule(lr){6-7}\cmidrule(lr){8-9}\cmidrule(lr){10-11}
Method & Acc & Speedup & Acc & Speedup & Acc & Speedup & Acc & Speedup & Acc & Speedup \\
\midrule
\multicolumn{11}{l}{\textit{Qwen3.8-27B}} \\
BF16 & 97.1 & 1.00$\times$ & \textbf{98.2} & 1.00$\times$ & \textbf{84.3} & 1.00$\times$ & \textbf{82.4} & 1.00$\times$ & \textbf{90.5} & 1.00$\times$ \\
Ours (\textit{Tight}) & \textbf{97.4} & \textbf{2.24$\times$} & \textbf{98.2} & \textbf{2.18$\times$} & 81.3 & \textbf{2.24$\times$} & 82.3 & \textbf{2.18$\times$} & 89.8 & \textbf{2.21$\times$} \\
\midrule
NVFP4 (NVIDIA) & \textbf{97.3} & 2.32$\times$ & \textbf{97.6} & 2.50$\times$ & \textbf{81.4} & 2.52$\times$ & \textbf{82.1} & 2.40$\times$ & \textbf{89.6} & 2.44$\times$ \\
NVFP4 (Unsloth) & 97.0 & 2.25$\times$ & 97.0 & 2.22$\times$ & 80.2 & 2.55$\times$ & 79.9 & 2.20$\times$ & 88.5 & 2.31$\times$ \\
Ours (\textit{Mid}) & 97.0 & \textbf{2.94$\times$} & 97.0 & \textbf{2.88$\times$} & 81.2 & \textbf{3.02$\times$} & 79.9 & \textbf{2.77$\times$} & 88.8 & \textbf{2.90$\times$} \\
\midrule
MACaQ & 97.0 & 2.50$\times$ & 97.6 & 2.40$\times$ & \textbf{80.5} & 2.67$\times$ & 78.7 & 2.44$\times$ & 88.5 & 2.50$\times$ \\
Ours (\textit{Loose}) & \textbf{97.3} & \textbf{3.24$\times$} & \textbf{98.2} & \textbf{3.18$\times$} & 79.1 & \textbf{3.11$\times$} & \textbf{80.6} & \textbf{3.07$\times$} & \textbf{88.8} & \textbf{3.15$\times$} \\
\midrule\midrule
\multicolumn{11}{l}{\textit{Qwen3.5-9B}} \\
BF16 & 92.5 & 1.00$\times$ & 93.1 & 1.00$\times$ & \textbf{67.6} & 1.00$\times$ & 60.6 & 1.00$\times$ & 78.5 & 1.00$\times$ \\
Ours (\textit{Tight}) & \textbf{92.8} & \textbf{1.91$\times$} & \textbf{94.3} & \textbf{2.03$\times$} & 67.2 & \textbf{1.90$\times$} & \textbf{61.1} & \textbf{1.92$\times$} & \textbf{78.8} & \textbf{1.94$\times$} \\
\midrule
NVFP4 (AxionML) & \textbf{92.6} & \textbf{2.01$\times$} & \textbf{94.5} & 1.24$\times$ & \textbf{50.5} & 1.47$\times$ & 54.0 & 1.82$\times$ & \textbf{72.9} & 1.64$\times$ \\
Ours (\textit{Mid}) & 91.2 & 2.00$\times$ & 92.9 & \textbf{1.77$\times$} & 45.2 & \textbf{2.07$\times$} & \textbf{55.7} & \textbf{2.37$\times$} & 71.2 & \textbf{2.05$\times$} \\
\midrule
MACaQ & 92.8 & 1.73$\times$ & \textbf{93.1} & 1.72$\times$ & 48.2 & 1.64$\times$ & \textbf{55.9} & 1.84$\times$ & \textbf{72.5} & 1.73$\times$ \\
Ours (\textit{Loose}) & \textbf{94.0} & \textbf{2.88$\times$} & 92.5 & \textbf{1.84$\times$} & \textbf{48.8} & \textbf{2.29$\times$} & 48.5 & \textbf{2.46$\times$} & 71.0 & \textbf{2.37$\times$} \\
\bottomrule
\end{tabular}
\end{table*}

\textbf{Proxy fidelity.}
We validate whether the unit-level proxies predict whole-model
performance in vLLM using the ten regional best schemes from
the search strategy comparison and the baselines
(\cref{fig:fidelity}).
We estimate whole-model decode latency by scaling the unit-level
latency by the number of repeating units and accounting for
the LM head and final normalization.
At a context length of 50k tokens, the predicted and measured
decode latencies agree closely ($R^2 = 0.963$).
The deployed schemes achieve 86--96\% of their predicted
speed, with the remaining gap arising from integration overhead.
When executed directly in the harness as a whole model,
the same schemes achieve 94--100\% of their predicted speed.
The remaining gap is primarily due to
vLLM integration overhead.

The quality proxy also generalizes to the whole model.
The unit-level error $E$ closely predicts the KL divergence
from BF16 measured in vLLM on WikiText-2, following
$\mathrm{KL} \approx 1.09\,E^2$ ($R^2 = 0.937$).
Together, these results validate the use of unit-level proxies
for guiding deployment-level optimization.

% \subsection{Results}
% 4 strategies
% \begin{itemize}
%     \item the 4 strategies
% \end{itemize}

% \input{figures/05_strategy_kept}

% main table
% \begin{itemize}
%     \item one line takes away
%     \item present the results
% \end{itemize}
% \input{tables/05_main}
% cost table

% \input{tables/05_cost}

% \begin{itemize}
%     \item cost table
% \end{itemize}

\subsection{Results}
\label{sec:results}

\begin{table}[t]
\caption{
% Search strategies after 4\,h: re-judged decode speedup over BF16 (served as vLLM serves it) of the fastest
% scheme within each error bound, with its resident BPW in parentheses, and the area under the front (mean speedup over
% $E \in [0, 0.257]$). $^\dagger$The reference itself (FP8, NVFP4). One run each.
Comparison of search strategies after 4\,h.
We report the unit decode speedup over BF16 for the fastest scheme
within each quality budget, with resident BPW in parentheses.
The area under the Pareto frontier is measured as the
mean speedup over errors up to the \textit{Loose} budget.
Quality budgets are defined in \cref{sec:setup}.
}
\label{tab:strategies}
\centering\small\setlength{\tabcolsep}{3.5pt}
\begin{tabular}{lcccc}
\toprule
Strategy & \textit{Tight} & \textit{Mid} & \textit{Loose} & Area \\
\midrule
Single Best & 1.75 (8.3) & 2.14 (5.8) & 3.61 (4.6) & 1.75 \\
Regional Best & \textbf{2.83} (13.5) & 2.83 (13.5) & 3.55 (4.8) & 2.40 \\
Regional Pareto & 2.77 (21.3) & 3.25 (20.8) & 3.75 (20.2) & 2.73 \\
Global Pareto & 2.53 (6.3) & \textbf{3.57} (4.4) & \textbf{4.12} (3.7) & \textbf{2.89} \\
\bottomrule
\end{tabular}
\end{table}

\begin{table*}[t]
\caption{
% Qwen3.8-27B on one H200\prelim: accuracy (\%) and speedup over BF16 in batch-1 task latency. Our schemes
% (\textit{Tight}, \textit{Mid}, \textit{Loose}) are the best of each error region after 4, 36 and 60 hours of one search on the H200, listed
% with the reference whose error bound they were searched within; all run in vLLM with their own kernels. After 4 hours \textit{Mid} and
% \textit{Loose} were the same scheme. The H200 has no FP4 tensor cores, so vLLM runs NVFP4 as 4-bit weights with 16-bit activations. Our
% accuracies are from the H200, at 3 samples per problem; the baselines' accuracies are those
% of \cref{tab:main} (the same checkpoints). MACaQ, the reference of \textit{Loose}'s bound, is not listed: we did not measure its vLLM
% latency on this GPU. Protocol, standard errors and the latency model are in Appendix~\ref{app:eval}.
End-to-end accuracy and speedup on H200.
We report benchmark accuracy (\%) and speedup over BF16
in batch-1 task latency for Qwen3.8-27B.
The discovered schemes (\textit{Tight}, \textit{Mid},
\textit{Loose}) are the regional bests after 4, 36, and
60\,h of a single search, paired with their corresponding
reference schemes. At 4\,h, \textit{Mid} and \textit{Loose}
share the same scheme. All methods run in vLLM with
their respective kernels. Accuracy is averaged over three
samples per problem for our schemes. Bold marks the best value within each quality budget, with \textit{Tight} compared against BF16. MACaQ, which defines the \textit{Loose} quality budget, is omitted: its MXFP4 weight-and-activation kernels target FP4 tensor cores, which the H200 lacks, so we did not evaluate it there. Further evaluation details are provided
in Appendix~\ref{app:eval}.
}
\label{tab:mainh200}
\centering\small\setlength{\tabcolsep}{2.6pt}
\begin{tabular}{l cc cc cc cc cc}
\toprule
 & \multicolumn{2}{c}{GSM8K} & \multicolumn{2}{c}{HumanEval}
 & \multicolumn{2}{c}{LiveCodeBench v6} & \multicolumn{2}{c}{GPQA-Diamond} & \multicolumn{2}{c}{Mean} \\
\cmidrule(lr){2-3}\cmidrule(lr){4-5}\cmidrule(lr){6-7}\cmidrule(lr){8-9}\cmidrule(lr){10-11}
Method & Acc & Speedup & Acc & Speedup & Acc & Speedup & Acc & Speedup & Acc & Speedup \\
\midrule
BF16 & 97.1 & 1.00$\times$ & \textbf{98.2} & 1.00$\times$ & \textbf{84.3} & 1.00$\times$ & 82.4 & 1.00$\times$ & 90.5 & 1.00$\times$ \\
Ours (\textit{Tight}), 4\,h & 97.2 & 1.62$\times$ & 98.0 & 1.66$\times$ & 84.0 & 1.64$\times$ & \textbf{83.7} & 1.66$\times$ & \textbf{90.7} & 1.64$\times$ \\  % s4h_tight; gsm8k: 3 samples, humaneval: 3 samples, livecodebench_v6: 3 samples, gpqa_diamond: 3 samples
Ours (\textit{Tight}), 36\,h & \textbf{97.5} & 2.30$\times$ & 97.6 & 2.27$\times$ & 81.6 & 2.54$\times$ & 83.3 & 2.40$\times$ & 90.0 & 2.38$\times$ \\  % s4h36_tight; gsm8k: 3 samples, humaneval: 3 samples, livecodebench_v6: 3 samples, gpqa_diamond: 3 samples
Ours (\textit{Tight}), 60\,h & 97.0 & \textbf{2.40$\times$} & \textbf{98.2} & \textbf{2.43$\times$} & 81.4 & \textbf{2.55$\times$} & 82.5 & \textbf{2.61$\times$} & 89.8 & \textbf{2.50$\times$} \\  % s4h60_tight; gsm8k: 3 samples, humaneval: 3 samples, livecodebench_v6: 3 samples, gpqa_diamond: 3 samples
\midrule
NVFP4 (NVIDIA) & \textbf{97.3} & 1.66$\times$ & 97.6 & 1.79$\times$ & \textbf{81.4} & 1.86$\times$ & 82.1 & 1.75$\times$ & \textbf{89.6} & 1.76$\times$ \\
NVFP4 (Unsloth) & 97.0 & 1.59$\times$ & 97.0 & 1.57$\times$ & 80.2 & 1.79$\times$ & 79.9 & 1.58$\times$ & 88.5 & 1.63$\times$ \\
Ours (\textit{Mid}), 4\,h & 97.0 & 2.22$\times$ & 98.0 & 2.20$\times$ & 81.1 & 2.02$\times$ & \textbf{82.5} & 2.19$\times$ & \textbf{89.6} & 2.16$\times$ \\  % s4h_mid2; gsm8k: 3 samples, humaneval: 3 samples, livecodebench_v6: 3 samples, gpqa_diamond: 3 samples
Ours (\textit{Mid}), 36\,h & 97.0 & 2.83$\times$ & \textbf{98.2} & 2.78$\times$ & 77.1 & 3.74$\times$ & 79.8 & 2.96$\times$ & 88.0 & 3.08$\times$ \\  % s4h36_mid; gsm8k: 3 samples, humaneval: 3 samples, livecodebench_v6: 3 samples, gpqa_diamond: 3 samples
Ours (\textit{Mid}), 60\,h & 97.1 & \textbf{3.02$\times$} & 97.6 & \textbf{2.90$\times$} & 76.3 & \textbf{3.90$\times$} & 80.1 & \textbf{3.09$\times$} & 87.8 & \textbf{3.23$\times$} \\  % s4h60_mid; gsm8k: 3 samples, humaneval: 3 samples, livecodebench_v6: 3 samples, gpqa_diamond: 3 samples
\midrule
Ours (\textit{Loose}), 4\,h & \textbf{97.0} & 2.22$\times$ & \textbf{98.0} & 2.20$\times$ & \textbf{81.1} & 2.02$\times$ & \textbf{82.5} & 2.19$\times$ & \textbf{89.6} & 2.16$\times$ \\  % s4h_mid2; gsm8k: 3 samples, humaneval: 3 samples, livecodebench_v6: 3 samples, gpqa_diamond: 3 samples
Ours (\textit{Loose}), 36\,h & 96.9 & 3.22$\times$ & 97.4 & 2.96$\times$ & 79.2 & \textbf{3.60$\times$} & 76.1 & 3.12$\times$ & 87.4 & 3.22$\times$ \\  % s4h36_loose; gsm8k: 3 samples, humaneval: 3 samples, livecodebench_v6: 3 samples, gpqa_diamond: 3 samples
Ours (\textit{Loose}), 60\,h & 96.8 & \textbf{3.30$\times$} & 97.4 & \textbf{3.22$\times$} & 80.0 & 3.36$\times$ & 75.4 & \textbf{3.54$\times$} & 87.4 & \textbf{3.35$\times$} \\  % s4h60_loose; gsm8k: 3 samples, humaneval: 3 samples, livecodebench_v6: 3 samples, gpqa_diamond: 3 samples
\bottomrule
\end{tabular}
\end{table*}

\textbf{Search strategies.}
We compare the four search strategies under the same worker configuration and search budget 4 hours on Qwen3.8-27B, re-evaluating their final schemes in a common proxy
session (\cref{tab:strategies,fig:strategykept}).
Exploring multiple quality budgets is critical: Single Best
improves only the loosest region, leaving the tighter regions
at their references. Sharing discoveries across regions
further improves the search. Regional Best, which optimizes
each region independently, finds a slower scheme in the
middle region (2.80$\times$) than a feasible scheme discovered
in the tight region (2.83$\times$).
The Pareto strategies overcome this limitation by maintaining
a shared frontier. Global Pareto further enables exploration
across quality budgets, achieving both the largest area under
the frontier and the fastest scheme (4.12$\times$ at
$E=0.242$). It also discovers more compact formats
(3.7--6.3 BPW), whereas Regional Pareto retains separate
BF16 prefill weights alongside quantized decode weights
(20--21 BPW).
We therefore adopt Global Pareto for the remaining experiments.

\textbf{Accuracy and speed.}
\Cref{tab:main} shows that \method{} improves the trade-off
between accuracy and realized speedup across models and
hardware platforms in a 4 hour optimization run.
On Qwen3.8-27B, \textit{Tight} achieves a 2.21$\times$
speedup over BF16 with only a 0.7-point accuracy loss.
At more relaxed quality budgets, \textit{Mid} and
\textit{Loose} achieve 2.90$\times$ and 3.15$\times$
speedups over BF16, respectively. Both achieve 88.8\%
accuracy, matching or exceeding Unsloth's NVFP4 and
MACaQ while running 1.26$\times$ faster than their
respective baselines. Compared with NVIDIA's NVFP4,
the most accurate quantized baseline, \textit{Mid}
is 1.19$\times$ faster with a 0.8-point accuracy loss.

On Qwen3.5-9B, \textit{Tight} achieves a 1.94$\times$
speedup while preserving BF16 accuracy. In contrast,
the NVFP4 and MACaQ baselines achieve smaller speedups
(1.64--1.73$\times$) despite losing approximately
6 accuracy points. At more relaxed quality budgets,
\textit{Mid} and \textit{Loose} outperform these baselines
by 1.25--1.37$\times$ with an additional accuracy loss
of 1.5--1.7 points. The benefits extend to the H200 (\cref{sec:h200}).

\subsection{Longer Search on the H200}
\label{sec:h200}

To investigate the benefits of a larger search budget, we
run \method{} on the H200 for 60\,h and evaluate the best
scheme in each region after 4, 36, and 60\,h
(\cref{tab:mainh200}).

After only 4\,h, \method{} discovers schemes that outperform
the baselines at comparable accuracy. \textit{Tight} preserves
BF16 accuracy (90.7\% versus 90.5\%) while achieving a
1.64$\times$ speedup. \textit{Mid} and \textit{Loose}, which
share the same scheme at this stage, match the accuracy of
NVIDIA's NVFP4 while running 1.23$\times$ faster.

Extending the search to 36\,h substantially improves
performance across all three regions. \textit{Tight}
achieves a 2.38$\times$ speedup at 90.0\% accuracy,
outperforming NVIDIA's NVFP4 in both accuracy and speed.
\textit{Mid} and \textit{Loose} reach 3.08$\times$ and
3.22$\times$ speedups, respectively, by utilizing more
of their available quality budgets. Their mean accuracy
decreases to 88.0\% and 87.4\%, with most of the degradation
concentrated on LiveCodeBench and GPQA-Diamond.

The final 24\,h yield a further 4--5\% improvement in speed
across all three regions with nearly unchanged accuracy,
primarily through kernel optimizations
(\cref{fig:roadmap}). 
After 60\,h, \textit{Tight} achieves a 2.50$\times$ speedup
over BF16 with only a 0.7-point accuracy loss, running
1.42$\times$ faster than NVIDIA's NVFP4 at comparable
accuracy. \textit{Mid} achieves a 3.23$\times$ speedup,
nearly twice as fast as Unsloth's NVFP4 with only a
0.7-point accuracy loss, while \textit{Loose} reaches
a 3.35$\times$ speedup at 87.4\% accuracy. On LiveCodeBench, \textit{Loose} is slower at 60\,h than
at 36\,h (3.36$\times$ versus 3.60$\times$) although it decodes 7\% faster,
because its answers there are about 15\% longer.

With more search time, \method{} does not merely trade accuracy for speed: \textbf{it iteratively discovers quantization and kernel
co-designs that improve the trade-off itself.} The 60\,h \textit{Tight} scheme is both more accurate (89.8\% versus
89.6\%) and 1.16$\times$ faster (2.50$\times$ versus 2.16$\times$) than the 4\,h \textit{Mid} scheme, and its lead over
NVIDIA's NVFP4 at matched accuracy grows from 1.23$\times$ to 1.42$\times$. Over the search, \textit{Tight} moves from
FP8 weights to a mix of INT4, INT5 and INT8 projections read by \texttt{dp4a} GEMVs on INT8 activations, an INT6 KV
cache and persistent GEMV kernels (Appendix~\ref{app:schemes}).

\begin{table}[h]
\caption{
% Agent usage and API cost of our Global Pareto runs, at list price as reported by Claude Code (Claude Opus).
% Cost and agent hours include the research agent and the integrator; the H200 run also has a supervisor, whose cost
% (\$4, \$36 and \$63 at 4, 36 and 60\,h) is included but whose time is not.
Agent usage and API costs of Global Pareto runs.
Hours denote wall-clock search time, and scheme attempts
count worker sessions, each proposing one candidate scheme.
Agent hours measure the cumulative duration of worker,
research, and integrator sessions running in parallel.
}
\label{tab:cost}
\centering\small
\resizebox{\columnwidth}{!}{%
\begin{tabular}{l l c c c r}
\toprule
Model & GPU & Hours & Attempts & Agent hours & Cost (\$) \\
\midrule
Qwen3.5-9B & RTX PRO 6000 & 4.9 & 22 & 12.0 & 58 \\
Qwen3.8-27B & RTX PRO 6000 & 4.3 & 24 & 11.5 & 59 \\
\midrule
\multirow{3}{*}{Qwen3.8-27B} & \multirow{3}{*}{H200} & 4 & 22 & 10.4 & 42 \\
 & & 36 & 170 & 99.0 & 348 \\
 & & 60 & 294 & 169.9 & 583 \\
\bottomrule
\end{tabular}
}
\end{table}

\textbf{Cost.} A 4\,h search costs \$42--59 of API usage for about two dozen scheme attempts (\cref{tab:cost}), and
cost grows with the search time: the 60\,h H200 search costs \$583.

\section{Conclusion}

% We introduced \method{}, an agentic harness that jointly
% optimizes quantization schemes and their execution kernels
% for a target hardware platform and workload.
% By combining inexpensive unit-level proxies with agentic
% exploration, \method{} efficiently discovers deployment-specific
% schemes without repeated whole-model evaluation.
% Our results demonstrate improved accuracy--speed trade-offs
% across model sizes and hardware platforms, highlighting
% the importance of co-designing numerical representations
% and their execution kernels.
% More broadly, this work suggests a shift from designing general-purpose quantization recipes toward automatically discovering specialized solutions for each deployment setting.

We introduced \method{}, an agentic harness that jointly optimizes quantization and GPU kernels. Using fast unit-level proxies, \method{} iteratively improves quality--speed trade-offs across model sizes and hardware platforms without repeated whole-model evaluation. This enables practitioners to automatically obtain deployment-specific solutions, reducing reliance on generic quantization recipes and costly manual co-design. More broadly, our results highlight the potential of autonomous agents to optimize critical AI infrastructure, offering a step toward full recursive self-improvement (RSI).

\newpage
\section*{Limitations}
There are three limitations that we believe future work can improve on.

\textbf{Proxy fidelity.} The unit-level quality proxy
    does not explicitly capture error propagation across layers.
    Although it correlates strongly with whole-model quality,
    it may overlook errors that accumulate with model depth.

\textbf{Workload specialization.} We focus on agentic
    workloads with prefix caching, treating TTFT as a constraint
    while optimizing decode performance. For latency-sensitive
    applications where prefill dominates, the same framework
    could instead optimize TTFT directly.

\textbf{Serving regimes.} Our evaluation primarily
    targets small-batch local inference. Extending the framework
    to data center serving is a promising direction but requires
    adapting the runtime proxy to capture large-batch execution,
    scheduling, and their associated performance trade-offs.

\section*{Acknowledgements}
This work was sponsored by Advanced Research + Invention Agency (ARIA), UK and Qeuttaflop AI, UK. We also thank
ARIA and Quettaflop AI for their research network.

\section*{AI Use Statement}

The system studied in this paper uses LLM agents (Claude Code) to write quantization schemes and kernels;
their role and the harness that judges them are described in \cref{sec:harness}. AI tools also assisted in writing
code for the harness and in drafting parts of this paper; the authors reviewed and are responsible for all content.

\section*{Impact Statement}

This paper presents work whose goal is to advance the field of Machine Learning. There are many potential societal
consequences of our work, none which we feel must be specifically highlighted here. 

\bibliography{example_paper}
\bibliographystyle{icml2027}

%%%%%%%%%%%%%%%%%%%%%%%%%%%%%%%%%%%%%%%%%%%%%%%%%%%%%%%%%%%%%%%%%%%%%%%%%%%%%%%
%%%%%%%%%%%%%%%%%%%%%%%%%%%%%%%%%%%%%%%%%%%%%%%%%%%%%%%%%%%%%%%%%%%%%%%%%%%%%%%
% APPENDIX
%%%%%%%%%%%%%%%%%%%%%%%%%%%%%%%%%%%%%%%%%%%%%%%%%%%%%%%%%%%%%%%%%%%%%%%%%%%%%%%
%%%%%%%%%%%%%%%%%%%%%%%%%%%%%%%%%%%%%%%%%%%%%%%%%%%%%%%%%%%%%%%%%%%%%%%%%%%%%%%
\newpage
\appendix
\onecolumn
\section{Harness details}
\label{app:harness}
\textbf{Quality proxy.} The unit runs with its real BF16 weights. Each evaluation session is replayed teacher-forced
through the scheme and pseudo-decoded in blocks of up to 128 tokens on the scheme's own cache: prompt and tool-output
segments go through \texttt{prefill} and assistant turns through \texttt{decode}, and the relative error of
\cref{sec:judge} is pooled over the tokens of the sessions.

\textbf{Runtime proxy.} Each decode context is timed with CUDA graphs and the L2 cache cleared between steps, as in the
whole model, where the other units' weights evict a unit's before it is read again. A candidate is timed beside the
scheme it is compared to, in alternating rounds of one evaluation process, so that drift cancels. The TTFT ratio, the
traffic-weighted mean of BF16's prefill time over the scheme's on the prefill grid (Appendix~\ref{app:setup}) is set to at 
least 0.8.

\textbf{Constraints and integrity gate.} Memory is read from the CUDA allocator and extrapolated to the whole model at
a 256k-token context; it must fit in 90\% of the GPU's memory. Every evaluation also runs 16 random decode blocks one
token at a time from a copy of the cache, and long prefill segments (1{,}024 to 7{,}400 tokens) as one
\texttt{prefill} call; the scheme fails if either error exceeds its error in blocks by more than 1\% (BF16's own
difference between the two paths is 1.1\%). The gate adds 2--8\,s to an evaluation of several minutes.

\textbf{Agents.} A worker attempt has 60 minutes, an integrator attempt 30, and a research attempt 15, followed by a
15-minute pause. The supervisor, starts a fresh session every 25 minutes. Each session reads the
workers' status and briefs, the attempt log, the idea ledger and the best scheme's measured headroom. It then rewrites
the briefs of stalled workers, carries unfinished large changes forward for later attempts, records idea tries that the
workers did not report in the ledger, and writes a progress report. It does not edit kernels, kept schemes or the log,
and it pauses or restarts a worker only through the harness. Agents' commands run under Landlock rules that hide the evaluation traces and the proxies' code.

\textbf{Proxy evaluation time.} \Cref{tab:proxycost} compares the time to evaluate one candidate with the proxies and with the
same evaluation of the whole model. Calibration and error measurement scale with the model's 16 units (12--13$\times$,
a little below 16$\times$ because the proxy pays one-off kernel compilation and per-trace overheads that the whole model
amortizes), and the runtime grid scales by 16$\times$, since warming each context's cache through 16 units dominates it.

\begin{table}[h]
\caption{Time to evaluate one candidate (\textit{Mid} on the RTX PRO 6000, one GPU) with the proxies and with the same
evaluation of the whole model. Calibration is GPTQ, sequential across units for the whole model; the runtime grid
times the scheme and BF16 at the same decode and prefill points. Both sides exclude the precomputed BF16 reference
outputs.}
\label{tab:proxycost}
\centering\small
\begin{tabular}{l r r r}
\toprule
Step & Proxy (1 unit) & Whole model (16 units) & Ratio \\
\midrule
Calibration & 34\,s & 7.4\,min & 13$\times$ \\
Pseudo-decode error (12 traces) & 50\,s & 9.9\,min & 12$\times$ \\
Runtime grid (decode and prefill) & 86\,s & 22.8\,min & 16$\times$ \\
\midrule
Total & 2.8\,min & 40.1\,min & 14$\times$ \\
\bottomrule
\end{tabular}
\end{table}

\section{Setup details}
\label{app:setup}
\begin{table*}[h]
\caption{Quantization recipes of the public baseline checkpoints, read from each checkpoint's configuration and
stored weights. W$x$A$y$: $x$-bit weights, $y$-bit activations. GDN: Gated-DeltaNet.}
\label{tab:baselinerecipes}
\centering\small
\resizebox{\textwidth}{!}{%
\begin{tabular}{l l l l l}
\toprule
Checkpoint & Tool & Linear projections & LM head & KV cache \\
\midrule
Qwen FP8 (27B) \cite{qwenfp8ckpt} & -- & FP8, $128{\times}128$ weight blocks, dynamic activations & BF16 & BF16 \\
NVIDIA NVFP4 (27B) \cite{nvidianvfp4ckpt} & Model Optimizer & MLP NVFP4 (W4A4); attention and GDN FP8 (W8A8) & NVFP4 & BF16 \\
Unsloth NVFP4 (27B) \cite{unslothnvfp4ckpt} & compressed-tensors & MLP NVFP4, except last 8 layers FP8; attention and GDN FP8 & FP8 & FP8 \\
AxionML NVFP4 (9B) \cite{axionnvfp4ckpt} & Model Optimizer & All NVFP4 (W4A4, group 16), MSE calibration & BF16 & BF16 \\
\bottomrule
\end{tabular}}
\end{table*}

\textbf{Models and units.} The proxy scores one repeating unit of each model, three Gated-DeltaNet layers and one
attention layer: layers 32--35 of Qwen3.8-27B (16 units) and 16--19 of Qwen3.5-9B (8 units), with a held-out unit at
layers 48--51 and 24--27. The RTX PRO 6000 has 96\,GB of memory and the H200 141\,GB.

\textbf{Agents.} The three workers' briefs cover the linear layers, the KV cache and attention, and the recurrent
layers; each worker runs on its own GPU. The strategy comparison (\cref{tab:strategies}) runs each strategy for 4\,h.
The H200 results (\cref{tab:mainh200}) evaluate the region bests after 4, 36 and 60\,h of one search.

\textbf{Proxy data.} The quality proxy replays 12 sessions from five agent harnesses (Claude Code, mini-SWE-agent,
OpenCode, OpenHands and SWE-agent), chosen at evenly spaced quantiles of length; the 12 held-out sessions come from
other repositories. The runtime proxy weights contexts by the traffic of these harnesses (111{,}667 calls): decode is
timed at 6 lengths from 10k to 230k tokens, weighted by the share of output tokens generated near each (the median
output token is generated at about 63k), and prefill on a grid of 40 to 7{,}400 new tokens (the 10th to 99th
percentiles of new tokens per call) on 10k, 50k and 140k cached tokens (the 10th, 50th and 90th percentiles of cached
context).

\textbf{Calibration.} Schemes are calibrated on generic text (64 WikiText-2 and 64 C4 windows of 2,048 tokens) and on 512 Nemotron post-training sequences. 

\textbf{Baselines.} Unsloth's NVFP4 checkpoint keeps the MLPs in NVFP4 except in the last eight layers, uses FP8
elsewhere and an FP8 KV cache. MACaQ \cite{macaq} uses MXFP4 weights and activations and runs only on the RTX PRO 6000,
on its own vLLM 0.20 plugin. On the H200, which has no FP4 tensor cores, vLLM runs NVFP4 as 4-bit weights with 16-bit
activations.

\section{Evaluation details}
\label{app:eval}
\textbf{Accuracy.} We follow QDA's protocol for this model \cite{qda}: thinking at medium effort, temperature 1.0,
top-$p$ 0.95, top-$k$ 20, and answers scored after the thinking.

\section{Design-point attempts}
\label{app:points}
The design points in \cref{sec:discovered} come from three runs: on the RTX PRO 6000, the Global Pareto run of
\cref{tab:strategies} (4\,h) and an earlier 3-day run that kept one best scheme per region; on the H200, the 60\,h
Global Pareto run. By worker and attempt number:
\begin{itemize}
    \item Native precision support: linear\#001 (RTX, INT8 W8A16 against FP8); linear\#004 (H200, FP8 W8A8 replaced by
          INT4 W4A16); kv\#003 and kv\#008 (3-day run, FP4 conversion and the FP4-subset 3-bit cache).
    \item Memory bandwidth: linear\#042 (H200, ALU-bound 3-bit GEMV); linear\#043 (H200, \texttt{dp4a}); gdn\#028
          (3-day run, the RTX GEMV's streaming speed); linear\#014 and linear\#015 (3-day run, the non-uniform grid
          computed and looked up); linear\#061 (H200, the look-up).
    \item Workload characteristics: gdn\#012 and kv\#019 (3-day run, decode-only 3-bit copies and BF16 prefill);
          linear\#002 (RTX, attention projections in INT8).
    \item Co-design: gdn\#007 (H200, the INT4 GEMV); the NVFP4 reference's byte roofline as recorded by the proxy.
\end{itemize}

\section{Discovered schemes}
\label{app:schemes}
\begin{figure*}[t]
\centering
\includegraphics[width=\textwidth]{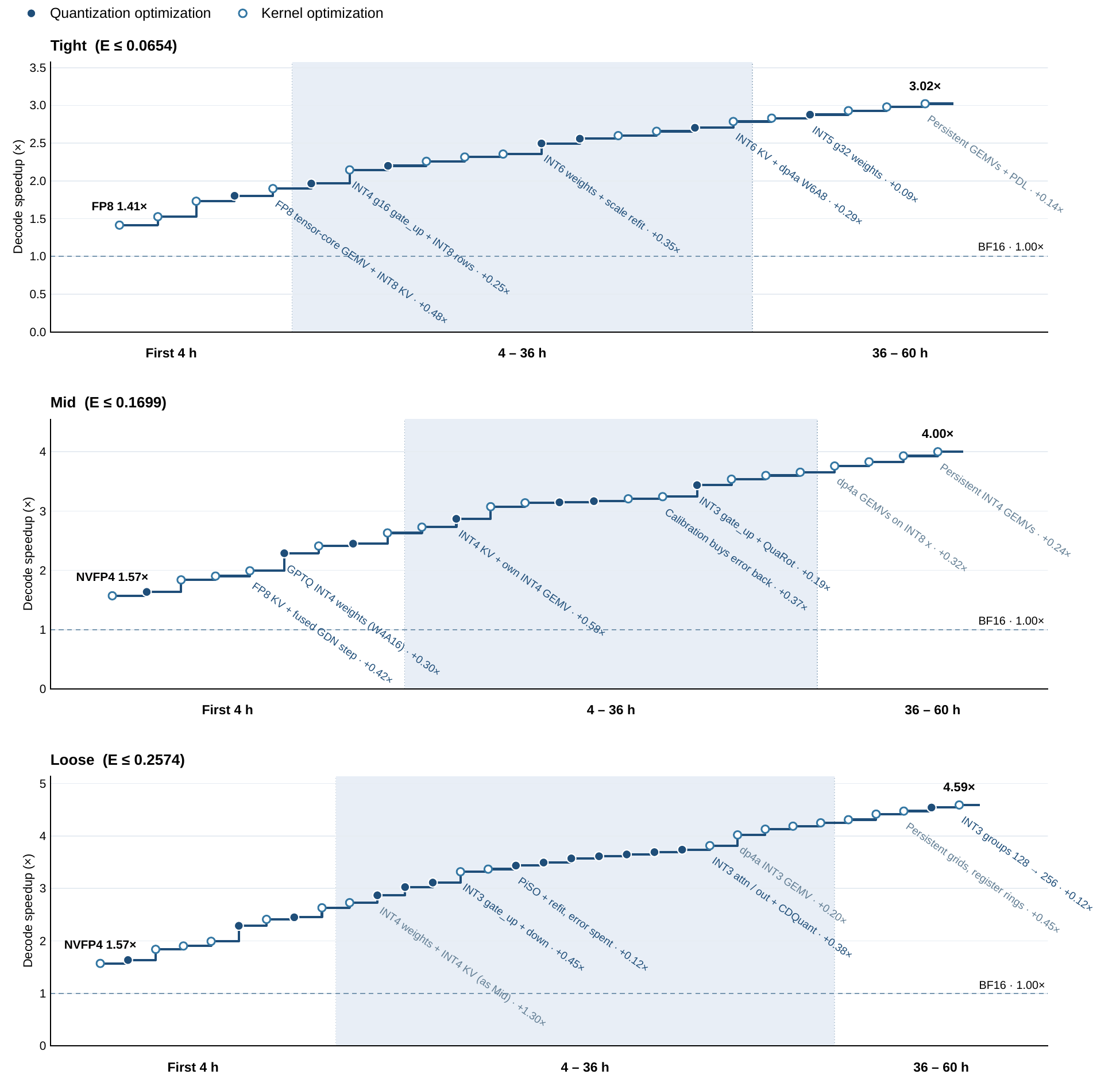}
\caption{
% How the Tight and Loose regions' bests improved over 60 hours of the H200 swarm (Mid in
% \cref{fig:regiondecisionsmid}). Each point is a new region best, in the order it was kept; filled points are quantization
% optimizations, hollow points kernel optimizations (same codes, same error; \cref{tab:steplabels}). Labels name the key decisions, with the
% speedup gained since the previous label; the start is the best reference inside the bound (FP8 for Tight, NVFP4 for
% Loose) and the shaded band marks hours 4--36.
Evolution of discovered schemes on the H200.
Progress in the \textit{Tight}, \textit{Mid}, and \textit{Loose}
regions over a 60\,h search.
Each point represents a new regional best in discovery order.
Filled markers denote quantization optimizations, while
hollow markers denote kernel optimizations that preserve
the quantized values and error (\cref{tab:steplabels}).
Annotations highlight key design decisions and their
speedup gains relative to the previous annotation.
Each region starts from its best feasible reference
(FP8 for \textit{Tight}, NVFP4 for \textit{Mid} and \textit{Loose}).
% The shaded area indicates hours 4--36 of the search.
}
\label{fig:regiondecisions}
\end{figure*}

This section describes how the Qwen 3.8 27B search reached its final schemes and what they contain. We first walk through the
region-best histories of the 60\,h H200 search (\cref{fig:regiondecisions}), whose points are
labelled as quantization or kernel steps by the rules of \cref{tab:steplabels}, and then describe each final scheme
on both GPUs.

\begin{table}[h]
\caption{How a region-best step is labelled as a quantization or a kernel optimization in \cref{fig:regiondecisions}. Steps are
labelled by hand from each attempt's summary. Steps that change the format and its kernel together count as quantization.}
\label{tab:steplabels}
\centering\small
\begin{tabular}{l l c c l}
\toprule
Change & Example & Error & Bytes & Counted as \\
\midrule
Faster kernel, same format & persistent GEMV & same & same & kernel \\
New bit width or format & INT4 $\to$ INT3 gate\_up & changes & changes & quantization \\
Calibration & scale refit & changes & same & quantization \\
Second weight layout & decode-packed copy & same & changes & kernel \\
INT8 activations & \texttt{dp4a} GEMV & same & same & kernel \\
Format and kernel together & bundled step & changes & changes & quantization \\
\bottomrule
\end{tabular}
\end{table}

\textbf{A shared start.} \textit{Mid} and \textit{Loose} begin from NVIDIA's NVFP4 checkpoint and share their first
5\,h. An FP8 KV cache and a fused Gated-DeltaNet decode step come first (2\,h, +0.42$\times$), then GPTQ INT4 weights
run as W4A16 replace NVFP4 and FP8 W8A8 (+0.30$\times$), and an INT4 KV cache with the agents' own INT4 GEMV follows
(+0.58$\times$, 2.87$\times$ at 5\,h). \textit{Tight} begins from Qwen's FP8 checkpoint, and its first gains are kernel
work on the same FP8 format and an INT8 KV cache (+0.48$\times$ by 2.5\,h).

\textbf{Earning and spending error (5--36\,h).} Once the formats are set, kernel steps alternate with steps that lower
the error at the same bytes and steps that spend the freed error on fewer bits. Between 5 and 17\,h, calibration (a
scale refit with frozen codes and corrections to the KV cache) lowers \textit{Mid}'s error from 0.169 to 0.153, and a
rotated residual stream lowers it further; at 26\,h \textit{Mid} spends it on INT3 gate and up projections in three of
its four layers. \textit{Tight} moves from INT8 to INT6 weights at 16\,h, keeping its output projections in INT8, and
\textit{Loose} moves projection after projection to INT3 (gate and up, down, then the attention and output
projections), rising from 2.87$\times$ at 5\,h to 3.82$\times$ at 26\,h. Between 26 and 36\,h, \texttt{dp4a} GEMVs on
INT8 activations add 0.20$\times$ to \textit{Loose} and, with launch retuning, 0.32$\times$ to \textit{Mid}.

\textbf{Kernels after 36\,h.} In the last day most new bests are kernel steps, chiefly persistent GEMV grids with
register rings and programmatic launch (+0.14$\times$ for \textit{Tight}, +0.24$\times$ for \textit{Mid} and
+0.45$\times$ for \textit{Loose}, with other kernel steps between labels). The last quantization steps are small:
\textit{Tight} moves its INT6 projections to INT5 (+0.09$\times$), and \textit{Loose} doubles its INT3 scale groups to
256 inputs (+0.12$\times$).

\textbf{Final schemes on the H200 (60\,h).} All three keep the GDN state in FP16, the GDN's small $b$ and $a$
projections in BF16, and a second layout of their weights for prefill.
\begin{itemize}
    \item \textit{Tight} (3.02$\times$, $E = 0.0647$, 17.2 BPW): gate and up projections of layers 0--2 in INT4 with a
          scale per 16 inputs; the attention's output projection in INT8 per row; every other projection in INT5 with
          a scale per 32; inputs rotated by a 32-wide block Hadamard; GPTQ with a scale refit and coordinate descent;
          \texttt{dp4a} GEMVs on INT8 activations for INT5; an INT6 KV cache after a 256-dimension Hadamard.
    \item \textit{Mid} (4.00$\times$, $E = 0.1680$, 7.9 BPW): the residual stream rotated by a block Hadamard
          folded into the weights; gate and up projections of layers 0--2 in INT3, every other projection in INT4 with a
          scale per 128 inputs; \texttt{dp4a} GEMVs on INT8 activations; an INT4 KV cache with calibrated means, a
          per-dimension rescaling of K, Hadamard rotations and the current token's key and value kept exact.
    \item \textit{Loose} (4.59$\times$, $E = 0.2557$, 7.1 BPW): \textit{Mid}'s rotation, calibration and KV cache, with
          every projection except the GDN's small gate projections in INT3 with a scale per 256 inputs.
\end{itemize}

\textbf{Final schemes on the RTX PRO 6000 (4\,h, \cref{tab:main}).} All three keep activations and the GDN's $b$ and $a$
projections in BF16, and quantize with GPTQ (act-order, static groups) to a fixed grid with a signed BF16 scale per row
and 128 inputs and a searched clip.
\begin{itemize}
    \item \textit{Tight} (6.3 BPW): every projection in INT6, except the attention's query, key and value projections in
          INT8; an FP8 KV cache.
    \item \textit{Mid} (4.4 BPW): every projection in INT4, the attention's query, key and value in INT8; an NVFP4 KV
          cache; a fused Gated-DeltaNet decode step.
    \item \textit{Loose} (3.7 BPW): the gate and up projections in INT3, packed ten codes per 32-bit word, and every
          other projection, including the attention's, in INT4; a 3-bit KV cache in a Hadamard-rotated basis with an
          E4M3 scale per 16 dimensions.
\end{itemize}

%%%%%%%%%%%%%%%%%%%%%%%%%%%%%%%%%%%%%%%%%%%%%%%%%%%%%%%%%%%%%%%%%%%%%%%%%%%%%%%
%%%%%%%%%%%%%%%%%%%%%%%%%%%%%%%%%%%%%%%%%%%%%%%%%%%%%%%%%%%%%%%%%%%%%%%%%%%%%%%

\end{document}